\documentclass{article}

\PassOptionsToPackage{numbers}{natbib}
\usepackage[eandd,final]{neurips_2026}
\usepackage{caption}
\usepackage{subcaption}

\usepackage[utf8]{inputenc} %
\usepackage[T1]{fontenc}    %
\usepackage{hyperref}       %
\usepackage{url}            %
\usepackage{booktabs}       %
\usepackage{amsfonts}       %
\usepackage{nicefrac}       %
\usepackage{microtype}      %
\usepackage{xcolor}         %
\usepackage{amsmath}
\usepackage{graphicx} 
\usepackage{enumitem}

\title{PhyTS: A Benchmark for Weak-Signal Recovery in Physics Time Series}

\newcommand\mitt{1}
\newcommand\kul{2}
\newcommand\tec{3}
\newcommand\ucsd{4}
\newcommand\mpis{5}
\newcommand\elli{6}
\newcommand\eth{7}
\newcommand\cfa{8}
\newcommand\yal{9}
\newcommand\grin{10}

\newcommand{\wrappedcell}[2][5cm]{%
  \begin{tabular}{@{}p{#1}@{}}%
    \parbox{#1}{%
      \centering
      \linespread{1.2}\selectfont
      #2\par
    }%
  \end{tabular}%
}
\author{
   {\fontsize{11}{13}\selectfont The PhyTS Collaboration} \vspace{6pt}
    \\
    \textbf{\wrappedcell[13cm]{
    Benedict~Armstrong$^{\mpis, \elli, \eth}$ \quad
    Jeroen~Audenaert$^{\mitt, *}$ \quad
    Hannah~P.~Binney$^{\mitt}$ \quad
    Alice~Cheng$^{\mitt}$ \quad
    Maarten~De~Vos$^{\kul}$ \quad
    Luis~Felipe Koehler Domingues$^{\grin, \mitt}$ \quad
    Allison~Eto$^{\mitt}$ \quad
    Mary~Feliz$^{\mitt}$ \quad
    Joseph~Formaggio$^{\mitt}$ \quad
    Jessica~T.~Fry$^{\mitt}$ \quad
    Philip~Harris$^{\mitt}$ \quad
    Ilay~Kamai$^{\tec}$ \quad
    Erik~Katsavounidis$^{\mitt}$ \quad
    Mykyta~Kliapets$^{\kul,\mitt}$ \quad
    Konstantinos~Kontras$^{\kul,\mitt}$ \quad
    Aobo~Li$^{\ucsd}$ \quad
    Paul~Pu~Liang$^{\mitt}$ \quad
    Daniel Muthukrishna$^{\mitt, \cfa}$ \quad
    Christina~Reissel$^{\mitt, *}$ \quad
    Daniela~Rus$^{\mitt}$ \quad
    T.~Konstantin~Rusch$^{\mpis, \elli}$ \quad
    Avi Shporer$^{\mitt}$ \quad
    Penny~L.~Slocum$^{\yal}$\quad
    Talia~E.~Weiss$^{\yal}$ \quad
    Lindley~A.~Winslow$^{\mitt}$ \quad
    Kyungseop~Yoon$^{\mitt}$ \quad
    }}\\
  \vspace{0.01em}
  \\
  \wrappedcell[12cm]{
   $^{\mitt}$Massachusetts~Institute~of~Technology,
   $^{\kul}$KU Leuven,
   $^{\tec}$Technion - Israel Institute of Technology,
   $^{\ucsd}$University of California San Diego,
   $^{\mpis}$Max Planck Institute for Intelligent Systems,
   $^{\elli}$ELLIS Institute Tübingen,
   $^{\eth}$ETH Zurich,
   $^{\cfa}$AstroAI, CfA $\mid$ Harvard \& Smithsonian,
   $^{\yal}$Yale University,
   $^{\grin}$Grinnell College
  }
}

\begin{document}

\maketitle

\begingroup
\renewcommand\thefootnote{*}
\footnotetext{Correspondence: \{creissel,jeroena\}@mit.edu}
\endgroup

\begin{abstract}
We introduce PhyTS, a benchmark suite of precision physics time series datasets for machine learning, spanning experiments in gravitational-wave detection, dark matter searches, neutrino mass determination, and stellar variability detection. Despite their diverse physics goals, these domains share a common challenge: recovering weak, structured signals and estimating underlying physical parameters from noise-dominated measurements.
Unlike standard sequence modeling benchmarks such as audio and speech, these data exhibit non-Gaussian and non-stationary noise, long-range temporal correlations, detector-specific systematics, irregular sampling, and signals that are sparse, weak, or only partially modeled. As a result, they provide a challenging testbed for evaluating whether modern AI methods can support downstream scientific inference.
We provide standardized tasks, data splits, and evaluation protocols for denoising, signal recovery, and parameter inference across physics domains, along with baseline results. By unifying diverse weak-signal inference problems under a common framework, this benchmark aims to enable reproducible evaluation and accelerate the development of more robust, interpretable, and physically grounded methods for physics time series analysis.
\end{abstract}

\section{Introduction}
\label{sec:introduction}
The frontier of modern physical science involves probing the rarest, farthest, and faintest signals in our universe. These signals arise from the collisions of massive black holes, the elusive traces of neutrinos and dark matter, and the faint light from stars. While fundamentally different experimental apparatuses are used to probe these diverse signals, ranging from massive observatories like LIGO to table-top dark matter experiments, they all produce a common datatype: \textit{time series}, or a sequence of measurements indexed by time. Detectors record voltages, photon counts, and field amplitudes as functions of time to extract quantities of scientific interest. Ultimately, the fidelity with which these weak signals can be recovered from noisy data sets a hard ceiling on what can be learned about the universe.

While modern machine learning has achieved remarkable success on standard time series benchmarks, these datasets predominantly feature stationary, Gaussian noise, Markovian processes and simple temporal dependencies. In contrast, scientific time series from physics experiments exhibit complex characteristics that challenge current methods: non-stationary noise structures, long-range correlations spanning orders of magnitude in time, rare signal events buried in realistic detector backgrounds, and physically-constrained parameter spaces where false positives have scientific consequences. This fundamental mismatch has created a significant gap between benchmark performance and real-world scientific applications, limiting the adoption of ML methods in experimental physics where they could enable breakthrough discoveries.

Existing time series benchmarks inadequately prepare models for scientific applications due to three critical limitations (1) \textbf{unrealistic noise assumptions}: most benchmarks use Gaussian noise rather than the complex, frequency-dependent backgrounds found in real detectors (2) \textbf{missing physics constraints}: standard metrics ignore that scientific applications require not just accuracy but interpretable confidence estimates and respect for physical laws and (3)\textbf{ simplified temporal structure:} scientific signals often exhibit multi-scale dependencies and rare transient events that are poorly represented in current datasets. These limitations have hindered progress in applying modern ML to experimental physics, where improved analysis methods could accelerate scientific discovery.

PhyTS advances scientific machine learning along several dimensions. (1) We introduce more realistic complexity with our physics domains spanning 12 orders of magnitude in sampling rate with authentic detector noise, non-stationary backgrounds, and scientifically meaningful signal-to-noise ratios. (2) We introduce physics-informed evaluation via task formulations that reflect real experimental constraints, and noise reduction across orders of magnitude of signal frequency. (3) We introduce systematic analysis through comprehensive baseline comparisons revealing fundamental limitations of current architectures on physics data, including transferability across physics domains. (4) We add actionable insights with guidelines for practitioners on architecture selection, uncertainty quantification, and domain adaptation for physics time series, supported by ablation studies across noise conditions and signal strengths.

By unifying these problems under a common framework with standardized splits, protocols, and baselines, PhyTS aims to emphasize the distinct challenges in physics time series and accelerate the development of AI methods better suited to real-world temporal data. The resulting datasets set the stage for the training of foundation models needed for genuine physics discovery.

\section{Related work}

\paragraph{Current time series benchmarks.} A number of suites have driven progress in time series modeling over the past decade. The UCR and UEA archives~\cite{dau2019ucr,bagnall2018uea} remain the standard reference for univariate and multivariate classification, while the Monash archive~\cite{godahewa2021monash} plays an analogous role for forecasting. More recently, long-horizon forecasting benchmarks such as those assembled by \cite{zhou2021informer} and \cite{wu2023timesnet}, and foundation-model evaluations such as LOTSA~\cite{woo2024moirai} and GIFT-Eval~\cite{aksu2024gifteval}, have pushed sequence lengths into the thousands and diversified the covered domains. These suites, however, focus predominantly on economic, energy, traffic, and consumer-sensor data; their sequence lengths typically cap in the $10^3$--$10^5$ range, their sampling rates rarely exceed the Hz scale, and their noise processes are overwhelmingly assumed to be stationary and near-Gaussian.

The closest related dataset, SciTS, provides scientific time series in 12 domains~\cite{SciTS} with 54\,023 instances. With PhyTS, we focus on depth and difficulty within a single domain: for example, our gravitational-wave subset alone contains 1.9\,million instances with the goal of enabling training and adaptation of time-series foundation models. PhyTS moreover provides additional physics information such as signal-to-noise ratio and the multi-channel structure of real detector pipelines. Our main focus lies on targeting regimes where current ML approaches remain unsatisfactory, for example long-inspiral binary neutron star signals that demand substantially greater temporal context. We therefore regard SciTS and PhyTS as complementary.

\paragraph{Domain-specific datasets and baselines.} Prior work on domain-specific benchmarks and models spans several physics subfields. In \textit{gravitational-wave parameter estimation}, simulation-based deep learning methods~\cite{chatterjee2024amplfi,Dax:2024mcn} enable fast inference, and the mock data challenge of~\cite{PhysRevD.107.023021} provides a key precedent. Our LIGO benchmark extends this by incorporating longer binary neutron star signals, restricting to real detector noise, and introducing a held-out O3a test set to evaluate cross-run generalization.
For \textit{stellar variability classification} \citep{Audenaert2025}, random-forest and gradient-boosting pipelines applied to hand-crafted features~\cite{audenaert2021,Kuszlewicz2020} have been the standard approach in space-based photometry, and recent deep-learning work has explored CNNs~\cite{Hon2018,olmschenk2021tessflare} and transformer-based architectures~\cite{Donoso-Oliva2023,pan2024astroM3} on TESS and Kepler light curves \citep{gregory2026}. Our TESS benchmark builds directly on the variable-star catalog of~\cite{kliapets2026} and extends it by providing 10-minute-cadence data and by releasing a value-added rotation-frequency regression task. For \textit{axion dark matter time series denoising}, the TIDMAD release~\cite{fry2025tidmad} from the ABRACADABRA experiment established the task and reported baselines using moving averages, Savitzky--Golay filters, and fully-connected, U-Net, and transformer architectures. We use the same underlying raw data but reorganize it for compatibility with standard ML dataloaders and for consistent evaluation across our suite. For \textit{cyclotron radiation emission spectroscopy event reconstruction}, existing Project 8 analyses~\cite{AshtariEsfahani:2019mxy,Project8:2022hun, Project8_PhysRevC.109.035503, Project8_Viterbi} operate on short-time Fourier transform spectrograms with track-finding algorithms; recent exploratory ML work has applied CNNs to these spectrograms~\cite{Project8_UNet}. Our benchmark departs from this tradition by targeting reconstruction directly from the raw time series, exposing information that may be lost when collapsing to a spectrogram.

\paragraph{Problem Statement. }Existing time series benchmarks fall into two categories: \emph{general-purpose suites}, which span domains but assume a small range of sampling rates and near-Gaussian stationary noise, and \emph{physics-specific benchmarks}, which, by contrast, provide depth within a single experiment but lack breadth. Our suite bridges this gap, contributing four benchmarks that together provide:
\begin{itemize}[noitemsep]
    \item \textbf{Broad range in sampling rate}, spanning twelve orders of magnitude across tasks.
    \item \textbf{Diverse sequence lengths}, from hundreds to millions of samples per instance.
    \item \textbf{Realistic noise structures}, including non-stationary, glitch-prone detector backgrounds.
    \item \textbf{Grounding in concrete scientific measurements}, where each predicted value propagates transparently into a downstream physics result, enabling evaluation by scientific impact.
\end{itemize}

\section{Dataset description}
\label{sec:datasets}

\begin{figure}[t]
    \centering \includegraphics[width=1\linewidth]{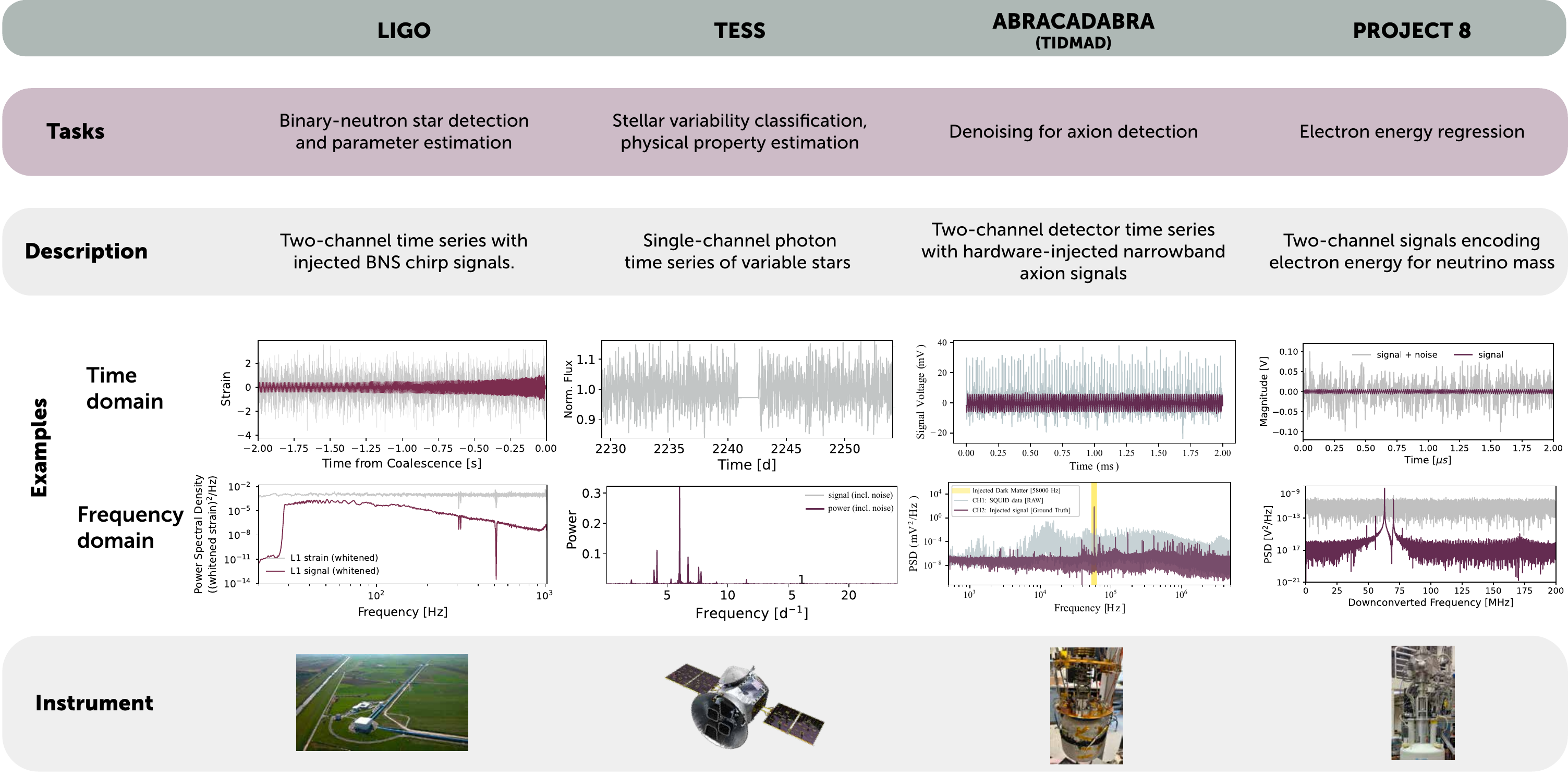}
    \caption{Representative examples from each PhyTS benchmark. Top rows of the example show time-domain signals; bottom rows show frequency-domain representations (power spectral density or FFT). Time series lengths vary from 61\,${\mu}$s (Project 8) to 27.4 days (TESS). Each domain exhibits realistic detector noise, non-stationary backgrounds, and the signal morphologies that motivate the respective inference tasks: chirp detection (LIGO), variability classification (TESS), narrow-band signal recovery (ABRACADABRA), and frequency tracking (Project 8).}
    \label{fig:overview}
\end{figure}

We introduce four benchmark datasets drawn from distinct experimental physics domains: gravitational-wave detection, exoplanet and stellar variability surveys, axion dark-matter search, and neutrino-mass measurement. Together they span roughly twelve orders of magnitude in sampling rate (from sub-mHz to several hundred MHz) and mix real and simulated signal and background regimes. Each dataset was selected because the underlying scientific task is poorly served by existing time series benchmarks, either because sequences are too long, sampling rates are too high, backgrounds are non-Gaussian and non-stationary, or signals are subtle enough that standard architectures struggle to separate them from realistic noise. 
Our datasets follow standard guidelines and are AI-ready following FAIR principles~\cite{wilkinson2016fair}. 
An overview is provided in Table~\ref{sample-table}; detailed descriptions of each dataset follow in the subsections below. Fig.~\ref{fig:overview} illustrates representative examples from each subset. Appendix~\ref{appendix:metadata} details the data format and metadata for all datasets. All data are publicly available on Hugging Face \href{https://huggingface.co/datasets/PhyTS-team/PhyTS-bench}{PhyTS-team/PhyTS-bench}.

\begin{table}[h]
  \caption{Summary of the four benchmark datasets across physics domains, number of channels, sampling rate, signal and background origin, segment length and signal-to-noise ratio (SNR).}
  \label{sample-table}
  \centering
  \small
  \setlength{\tabcolsep}{4pt}
  \begin{tabular}{@{}l|llll@{}}
    \toprule
                     & \textbf{Gravitational Waves}                 & \textbf{Stars \& Exoplanets}                        & \textbf{Dark Matter}              & \textbf{Neutrino Mass}          \\
    \midrule
    Experiment           & LIGO           & TESS                           & ABRACADABRA                  & Project 8            \\
    Channels & 2 & 1 & 2 & 2 \\
    Sampling rate    & 2048\,Hz                       & 0.56 -- 1.67\,mHz                      & 10\,MHz                      & 403\,MHz                    \\
    Signal           & Simulated                     & Real                                 & Hardware injection           & Simulated                   \\
    Background       & Real            & Real                     & Real           & Simulated        \\
    Segment length      & 64\,s                          & 27.4 d              & 1\,s & 61\,${\mu}$s \\ %
    SNR              & 5 -- 50                         & 0.3 -- 140                      & 0.02 -- 200           & 3 -- 25               \\
    \bottomrule
  \end{tabular}
\end{table}

\subsection{Gravitational waves}
Binary neutron star (BNS) mergers are of particular astrophysical interest because they produce electromagnetic counterparts and thereby enable multi-messenger astronomy. Rapid detection and low-latency estimation of source properties are essential for triggering electromagnetic and neutrino follow-up before the counterparts fade. The proposed dataset provides a standard reference for BNS performance evaluation. 

The dataset contains 1{,}900{,}000 two-channel samples, one channel per Laser Interferometer Gravitational-Wave Observatory (LIGO) detector~\citep{LIGOScientific:2014pky}. Each sample is a 64\,s segment sampled at 2048\,Hz, consisting of real detector background with an injected, chirp-like signal that mimics the response of the two detectors to a gravitational wave from a BNS merger. Backgrounds are drawn from LIGO's third observing run (O3)~\citep{KAGRA:2023pio}, restricted to segments passing standard data-quality vetoes, and are non-stationary and non-Gaussian. To remove any coherent astrophysical signal present in the data, we draw each detector's background window independently before injecting the generated signal. To probe generalization across observing periods, we draw 720{,}000 training samples from O3b and hold out 180{,}000 validation samples and 1{,}000{,}000 test samples from O3a. Signals are generated with the \texttt{IMRPhenomPv2}~\citep{PhysRevD.100.044003} waveform approximant; component masses, spins, sky location, orientation, polarization, coalescence phase, and redshift are sampled from astrophysically motivated priors. The background in each 64\,s segment is whitened using an adjacent 64\,s stretch to estimate the power spectral density, and the same whitening filter is applied to the injection. For the training set, signal amplitudes are rescaled so that the network signal-to-noise ratio (SNR) is distributed uniformly from 5 to 50. Validation and test samples are not rescaled but instead selected by rejection sampling with the criterion $5 \le \mathrm{SNR} \le 50$. Appendix~\ref{appendix:metadata} details the waveform parameter priors and the SNR distributions. This dataset was curated with the \texttt{ml4gw} library~\citep{Benoit2025}.

\subsection{Stars and exoplanets}

The Transiting Exoplanet Survey Satellite (TESS;~\cite{ricker2015tess}) is an all-sky space-based photometric survey. TESS observes the sky one sector at a time. In each sector, it simultaneously monitors the brightness, in visible light, of a large number of stars within a field of view stretching 5.6\% of the entire sky, for 27.4 days continuously. Once the 27.4-day observing sequence is completed, TESS shifts to monitoring an adjacent sector on the sky. In this way TESS has observed to date $\sim99\%$ of the sky, with most of the sky observed in multiple sectors.  

The investigation of variable stars, stars whose brightness varies with time, constitutes a fundamental pillar of contemporary astrophysics. In fact, observing a large number of variable stars is one of the motivations for the TESS mission. However, large datasets such as the one provided by TESS present a challenge for the identification of the various classes of variable stars, since the identification process must be automated, efficient in resources, and accurate.

The dataset consists of real TESS light curves extracted with the TESS--\textit{Gaia} Light Curve pipeline (TGLC;~\cite{han2023tglc}) from the Primary Mission (July 2018 -- July 2020) and first Extended Mission (July 2020 -- September 2022), sampled at 30-minute and 10-minute cadence, respectively. After applying TESS and TGLC quality flags, light curves contain $1{,}300 \pm 150$ measurements (Primary Mission) and $3{,}670 \pm 270$ (first Extended Mission), with per-point noise budgets of $3947.41 \pm 75.99$ \,ppm (= parts per million) per hour and $1570.32 \pm 33.89$\,ppm per hour. Unlike ~\cite{kliapets2026}, which downsampled Extended Mission 10-minute data to the Primary Mission 30-minute cadence, we provide the data as-is to preserve the finer temporal resolution. The labels build on the TESS variable-star catalog of~\cite{kliapets2026}, derived from~\cite{audenaert2021} and augmented with an instrumental-effects class from~\cite{gregory2026}. The resulting eight variability classes are: \texttt{APERIODIC} (1{,}436 long-period variables), \texttt{CONTACT\_ROT} (3{,}233 stars with surface inhomogeneities and contact binary stars), \texttt{DSCT\_BCEP} (6{,}542 intermediate- and high-mass p-mode pulsators), \texttt{ECLIPSE} (1{,}135 stellar eclipsing binaries and transiting exoplanet systems), \texttt{GDOR\_SPB} (4{,}183 intermediate- and high-mass g-mode pulsators), \texttt{RRLYR\_CEPH} (1{,}163 classical radial pulsators), \texttt{SOLARLIKE} (2{,}441 stars with solar-like oscillations), and \texttt{INSTRUMENT} (5{,}802 stars dominated by instrumental effects). Classes are compound where distinct physical mechanisms produce indistinguishable morphologies~\citep{audenaert2021}, and signals span near-sinusoidal oscillations, stochastic low-frequency variability, and sharp transit-like dips. The dataset is split 80/10/10 into training, validation, and test sets. Since multiple TESS light curves, from different TESS sectors, are available per unique \textit{Gaia} Data Release 3 (DR3) identifier (ID), the split ensures that no \textit{Gaia} DR3 ID appears in more than one split to avoid label leakage, with the exception of when different light curves for the same \textit{Gaia} DR3 ID have different labels due to variations in dominant variability detected in separate TESS sectors.

\subsection{Dark matter}

Axions are a well-motivated dark-matter particle candidate whose discovery would shed light on the nature of dark matter, one of the outstanding open problems in modern physics. The ABRACADABRA experiment (A Broadband/Resonant Approach to Cosmic Axion Detection with an Amplifying B-field Ring Apparatus)~\cite{PhysRevD.99.052012,PhysRevLett.122.121802,PhysRevLett.127.081801} searches for axion signals using a toroidal magnet and superconducting pickup loop coupled to a superconducting quantum interference device (SQUID) amplifier, in which an axion signal would appear as a narrow sinusoidal oscillation at a singular unknown frequency set by the axion mass, buried in broadband SQUID amplifier noise and temporally changing backgrounds.
 
The dataset consists of 8,200 two-channel examples broken into training, validation, and test data files of the TIDMAD (Time Series Dataset for Discovering Dark Matter with AI Denoising) data release~\cite{fry2025tidmad}. The full dataset contains $\sim10^{11}$ voltage samples of real ABRACADABRA SQUID read-outs with sinusoidal signals injected in hardware at known frequencies and amplitudes. TIDMAD ships ultra-long streams ($2.01 \times 10^{9}$ samples per file across 20 files) that require custom segmentation before standard dataloaders can read them, and its science split is unlabeled and reserved for limit-setting. We convert these into discrete examples by dividing the original release such that each example is a one-second segment sampled at 10 MS/s, with two channels: one records the hardware-injected signal in isolation (providing a ground-truth target) while the other records the full system response (signal plus real, non-white, non-stationary SQUID and detector noise) as seen at the read-out.  We additionally separate individual hardware injections into distinct segments and expose the per-segment injection parameters (most importantly the injected frequency) as metadata, making the dataset compatible with standard ML dataloaders. Injection frequencies span $[1.1\times10^3, 4.9\times10^6]$ Hz: the full signal sensitivity range of the detector. With our new release, the cleaning performance can be evaluated in dependence of the frequency, removing a key limitation of the original release. The new dataset is split into 4000/4000/200 training, validation, and test samples where all have hardware signal injection with slightly different environmental noise given the temporal separation of the data collection. The denoising task for ABRACADABRA is complex because the dark matter signal spans many orders of magnitude in frequency space, while the noise has structure and is non-stationary.

\subsection{Neutrino mass}

Project 8~\cite{Project8:2017nal} aims to directly measure the neutrino mass through measurements of the tritium beta decay energy spectrum near the maximum beta electron energy. It has pioneered Cyclotron Radiation Emission Spectroscopy (CRES), in which the kinetic energy of a beta-decay electron is inferred from the frequency of the microwave radiation it emits while spiraling in a magnetic field. Since the neutrino mass distorts the endpoint of the tritium beta spectrum, precise electron-energy measurements translate directly into a constraint on the neutrino mass.

The combination of a very high sampling rate and a low signal-to-noise ratio over long sequences remains poorly addressed by existing time series benchmarks. Current frameworks for event reconstruction primarily operate in the frequency domain by identifying tracks in time-frequency spectrograms~\citep{AshtariEsfahani:2019mxy, Project8:2022hun, Project8_Viterbi}.  These algorithms discard information encoded in the raw time series, notably features that may be sensitive to the electron's radial position within the detector cavity, which is likely important for achieving the target energy resolution.  This work provides raw time series data, which has not commonly been analyzed directly by Project 8, due to the relative difficulty of working in the time domain.

The dataset consists of 50,600 simulated events generated with a sample resonant cavity-based detector design, similar to the detector that will be used for the upcoming Cavity CRES Apparatus (CCA) experiment for Project 8.  High-fidelity simulations are generated using the Kassiopeia \cite{Furse_2017}
and Locust \cite{AshtariEsfahani_2019_locust} packages, which model the electron's motion in a magnetic field and the radio frequency (RF) signal and readout, respectively.  Each event has a duration of 6.1 $\times 10^{-5}$ s and comprises two read-out channels (in-phase and quadrature components of the signal, I and Q) sampled at 403\,MHz. The events are split 79/10/11\% into training, validation, and test sets, and span an electron kinetic-energy range of 100 eV. The signal is a frequency chirp, with the start frequency encoding the electron energy.  Two noise models are provided to emulate the thermal and electronic noise of the readout chain: white Gaussian noise and frequency-dependent noise, where the noise is affected by the resonant cavity structure.  Each noise model has two components (I and Q) which are added to the I and Q of the signal arrays.

\section{Benchmarks}
\label{sec:benchmarks}
Each dataset defines one or more benchmark tasks targeting a scientific quantity of interest, with evaluation metrics chosen to reflect physically meaningful performance. Unless stated otherwise, point predictions are evaluated with root-mean-squared error (RMSE) and the coefficient of determination ($\mathrm{R}^2$); classification tasks are evaluated with balanced accuracy.%

\paragraph{LIGO: chirp-mass regression.}
\textit{Task.} Point estimation of the chirp mass $\mathcal{M} = (m_1 m_2)^{3/5}/(m_1 + m_2)^{1/5}$ from two-channel (H1, L1) strain time series, conditioned on the presence of a compact-binary coalescence signal.
\textit{Metrics.} RMSE in solar masses ($M_\odot$) and $\mathrm{R}^2$ on the held-out injection set. %

\paragraph{TESS: variability classification and rotation regression.}
\textit{Task A (primary): variability classification.} Eight-class classification of stellar variability labels from a single-sector TESS light curve.
\textit{Metrics.} Overall balanced accuracy and confusion matrices.
\textit{Task B (secondary): near-core rotation regression.} For a subset of light curves (label=\texttt{GDOR\_SPB}), regression of the near-core rotation frequency $f_\mathrm{rot}$ (in $\mathrm{d}^{-1}$). \textit{Metrics.} RMSE and $\mathrm{R}^2$ on $f_\mathrm{rot}$, together with the mean absolute error in $\mathrm{d}^{-1}$.

\paragraph{TIDMAD: time series denoising for axion search.}
\textit{Task.} Denoising of raw SQUID voltage streams to enhance the detectability of narrow-band axion-like signals embedded in broadband noise.
\textit{Metrics.} The denoising score calculates the SNR of each example time series scaled by the injected frequency SNR. To achieve the final denoising score, we average across the full validation dataset, capturing the full dark matter signal frequency range. A higher score corresponds to more denoising, with the raw data normalized to produce a denoising score of 1. Full formulation, justification, and experiments with the denoising score formulation are found in a previous publication ~\cite{fry2025tidmad}.

\paragraph{Project 8: neutrino-mass-relevant energy regression.}
\textit{Task.} Regression of the electron kinetic energy $E$ (in eV) from the raw IQ time series of a single CRES event, conditioned on the presence of an event. This is the per-event quantity that propagates into the tritium endpoint fit used to constrain the neutrino mass.
\textit{Metrics.} RMSE and $\mathrm{R}^2$ in eV. 

\section{Baselines and experiments}
\label{sec:baselines}

Time series ML architectures typically include 1D CNNs, Transformers, and state-space models. Larger, more elaborate time-series foundation models have been developed that build on the same architectures, are pretrained on generic time series data, and aim to be universally adaptable across many time series domains.  We evaluate our benchmark tasks using task-specific supervised models with ML architectures: LinOSS \citep{rusch2025linoss}, S4D \citep{S4D}, and a vanilla CNN. We in particular focus on state-space models because of their strong performance and efficiency on long-range temporal dependencies. We additionally evaluate six pretrained time series foundation models: MOMENT \citep{goswami2024moment}, Chronos \citep{ansari2024chronos,ansari2025chronos2}, Time-MoE \citep{shi2025timemoe}, Granite-TTM \citep{ekambaram2024tiny}, TimesFM \citep{DasTimesFM}, and MOIRAI \citep{woo2024moirai}, in both zero-shot and (for TESS only) fine-tuned settings; fine-tuning for LIGO, TIDMAD, and Project~8 is not reported due to the substantially 
longer sequence lengths of these subsets (see Appendix~\ref{appendix:fm}). Beyond benchmarking model performance, these experiments evaluate whether current, public, time series foundation models can generalize to scientific weak-signal inference under non-stationary and long-range temporal structure. Results are reported in Table~\ref{tab:results}  below\footnote{See note on statistical reporting in Appendix~\ref{appendix:stat}.}, with additional details provided in Appendices~\ref{appendix:param} and ~\ref{appendix:fm}. All code for the baseline and experiments is publicly available at \href{https://github.com/kyoon-mit/PhyTS}{https://github.com/kyoon-mit/PhyTS}.

\begin{table}[h]
  \caption{Benchmark results across the four PhyTS datasets. Foundation models are evaluated in a zero-shot setting.}
  \label{tab:results}
  \centering
  \small
  \setlength{\tabcolsep}{4pt}
  \begin{tabular}{@{}l|cc|cc|c|cc@{}}
    \toprule
    & \multicolumn{2}{c|}{\textbf{Gravitational Waves}}
    & \multicolumn{2}{c|}{\textbf{Stars \& Exoplanets}}
    & \textbf{Dark Matter}
    & \multicolumn{2}{c}{\textbf{Neutrino Mass}} \\
    \cmidrule(lr){2-3} \cmidrule(lr){4-5} \cmidrule(lr){6-6} \cmidrule(lr){7-8}
    \textbf{Model} & RMSE & $\text{R}^2$ & Bal. Acc. & $\text{R}^2$ & Denoising score & RMSE [eV] & $\text{R}^2$ \\
    \midrule
    Mean baseline& 0.3001 & 0.000 & 0.125 & -0.017 & 1.00 & 28.83 & 0.000 \\
    LinOSS       & 0.2851 & 0.097 & 0.843 & 0.612 & \textbf{1.30} & 20.88 & 0.476 \\
    S4D          & \textbf{0.2630} & \textbf{0.232} & \textbf{0.887} & \textbf{0.665} & 0.89 & \textbf{15.68} & \textbf{0.704} \\
    CNN          & 0.2955 & 0.030 & 0.851 & 0.617 & -0.11 & 20.11 & 0.514 \\
    \midrule
    \midrule
    \multicolumn{8}{l}{Foundation models (zero-shot)} \\
    \midrule
    MOMENT-base      & \textbf{0.2999} & \textbf{0.001} & 0.8322 & \textbf{0.4318} & 0.46 & 25.22 & 0.236 \\
    Chronos-base     & 0.2998 & 0.002 & \textbf{0.8451} & 0.3962 & -0.88 & 25.22 & 0.235 \\
    Time-MoE-base    & 0.3007 & -0.004 & 0.7913 & 0.2727 & -- & 27.40 & 0.0977 \\
    Granite-TTM-base & 0.3002 & -0.001 & 0.7028 & 0.3660 & -1.03 & 26.61 & 0.149 \\
    TimesFM-base     & 0.3006 & -0.003 & 0.8277 & 0.1509  & -- & 25.77 & 0.202 \\
    MOIRAI-base      & 0.3000 & 0.001 & 0.8304 & 0.4230  & -2.77 & 26.48 & 0.157 \\
    \bottomrule
  \end{tabular}
\end{table}

\textbf{LIGO:} Models are applied to the injected gravitational-wave events from the two interferometers at Livingston and Hanford. To reduce training time, the time series are truncated to a 4\,s window from 59\,s to the coalescence at 63\,s, containing $2048 \,\mathrm{Hz} \times 4\,\mathrm{s} = 8192$ data points per channel. The windows are shifted by a random time between $-0.25$ and $0.25$ seconds. The experiment is set up as a regression of the binary neutron star chirp mass with a Gaussian negative log-likelihood loss objective. Training takes $\sim$35 hours on a single A100 GPU for the state-space models, and $\sim$6 hours for the CNN model.

\textbf{TESS:} Models are applied to the normalized time series. To reduce training time, the time series are truncated to $\sim$ 1,000 data points. Supervised accuracies are calculated across models of increasing parameter counts (See Appendix~\ref{appendix:param}), averaged over three runs per model size. Individual training runs are performed on a single GPU, with training times ranging from minutes to hours for individual lightweight models, to several days for fine-tuning foundation models.

\textbf{TIDMAD:}
Models are applied to the noisy Ch1 time series data (hardware injected signal plus non-white, non-stationary SQUID and detector noise). To reduce training time while minimizing loss of low frequency features, each 10 MS example time series is sub-divided into 10 kS sub-samples. The target value of the regression is the corresponding Ch2 injected signal time series, with MSE loss applied to the frequency domain. Training is done using a single GPU, with training times ranging from several hours for CNN and zero-shot foundational models to several days for the LinOSS model. 

\textbf{Project 8:}
For Project 8, the models are applied to the simulated I and Q components of a CRES electron signal read out from the detector.  While two noise models are provided in the data file, only the more realistic frequency-dependent (cavity-enhanced) noise model is used for the experiments.  The 24,576-sample-long time series is preprocessed by subtracting its mean and dividing by its standard deviation; otherwise, no preprocessing is performed.  The target value of the regression is the truth value of the electron energy.  Additionally, the Gaussian uncertainty on the energy is regressed, which has improved the electron energy regression in past tests. Trainings for all architectures are conducted on a single A100 GPU and take $\sim 12\text{h}$. 

\section{Discussion}

\subsection{Results}

\textbf{LIGO:}
Structured state-space models (S4D and LinOSS) achieve the strongest performance, with S4D obtaining the best RMSE and $\mathrm{R}^2$, consistent with the long-range structure of inspiral chirps favoring architectures that integrate information across the full sequence. %

\textbf{TESS:}
S4D performs best among the supervised models on both stellar variability classification and near-core rotation regression, followed by LinOSS. Among the foundation models, Chronos achieves the strongest zero-shot classification performance (0.845 balanced accuracy), and zero-shot probes remain well behind the supervised models on regression (best $R^2=0.432$, MOMENT, versus 0.665 for S4D). Fine-tuning (Appendix~\ref{appendix:fm}) closes most of the classification gap: full fine-tuning of Time-MoE reaches 0.877 balanced accuracy, within one point of S4D (0.887). On rotation regression, fine-tuned foundation models reach $R^2$ of 0.71--0.75 (Time-MoE and MOIRAI full fine-tuning, MOMENT with LoRA), above S4D. With 63 test stars, however, the star-level bootstrap 95\% intervals of these models (Appendix~\ref{appendix:stat}) still include the S4D score.

\textbf{TIDMAD:}
LinOSS achieves the best denoising performance, substantially outperforming zero-shot foundation models, many of which suppress the injected signal and underperform the baseline. Unlike prior work~\cite{fry2025tidmad}, it denoises across the full frequency range. The task is challenging due to extremely long sequences at high sample rates and narrow-band multi-frequency signals in realistic detector noise.%

\textbf{Project 8:}
S4D achieves the best energy reconstruction performance, substantially outperforming the zero-shot foundation models. The low SNR, long segment lengths, and complex signal structure make the dataset especially challenging and further demonstrate the effectiveness of state-space models for scientific time series.

\textbf{Summary of discussion:} 
Across the benchmark tasks, specialized supervised architectures consistently and substantially outperform zero-shot foundation models, particularly for weak-signal recovery, denoising, and precise regression tasks.
Foundation models show moderate performance on broad classification tasks and require extensive fine-tuning to become competitive, revealing a fundamental gap between general-purpose time series models and the demands of scientific inference. On TESS, the one dataset where we fine-tune, this gap closes: fine-tuned foundation models come within one point of the best supervised model on classification and match or exceed it on rotation regression. Crucially, this underperformance is not inherent to deep learning or neural sequence models, but reflects foundation models' lack of exposure to physics-grade time series during training. With access to PhyTS for pretraining and fine-tuning, models demonstrate substantial improvement, suggesting that domain-specific foundation models trained on representative physics data could dramatically advance both scientific discovery and the broader time series modeling landscape.

\subsection{Broader Impact}
This work presents a deliberate departure from many time series benchmarks in machine learning, which often raise significant ethical and privacy concerns due to their reliance on human-generated data, such as medical records, financial transactions, or biometric measurements. In contrast, PhyTS draws exclusively from fundamental physics experiments and simulations, eliminating privacy, fairness, and surveillance considerations that typically require careful discussion in broader impacts sections. The datasets span gravitational-wave detection (LIGO), stellar variability (TESS), dark-matter searches (ABRACADABRA), and neutrino physics (Project 8), none of which involve human subjects or personal information. This design choice reflects a deliberate commitment to advancing AI methods for science in a domain where the primary risk is scientific misunderstanding rather than harm to individuals or communities. By establishing robust benchmarks grounded in physics rather than human data, we aim to provide a testing ground for developing and evaluating time series models that sidesteps the ethical complexities inherent in many contemporary datasets, while simultaneously enabling more responsible development of AI tools for scientific discovery.
\subsection{Limitations}
\label{sec:limitations}
\textit{Coverage of scientific domains.} While PhyTS spans a wide range of regimes within experimental physics, it does not cover scientific time series outside of physics, such as those arising in biological or engineering applications. We view these as complementary rather than missing: tasks of that kind are already addressed by existing time series benchmarks ~\cite{dau2019ucr, zhou2021informer, SciTS,goktas2025tempusbench}, whereas PhyTS targets regimes that prior suites underrepresent.

\textit{Domain shift between simulation and real data.} Two of our four datasets rely partly on simulation, whether for signals (LIGO), backgrounds (Project 8), or both. This is a practical necessity: the underlying physical events of interest are either rare (only a couple of confirmed binary neutron-star observations to date) or the detector setup is not yet operational (Project 8), so realistic large-scale datasets cannot be assembled from real detections alone. We mitigate the resulting transferability gap by using state-of-the-art domain-specific simulators (e.g.\ \texttt{IMRPhenomPv2} waveforms, Locust and Kassiopeia for CRES) and by using real detector noise wherever possible. Where real data are used directly, as in the TESS classification task, label and reference uncertainty become the dominant concern, since class assignments are inherited from prior catalogs and rotation-frequency targets follow an asymptotic approximation calibrated on a restricted stellar regime. This also implies that the catalog is not a random sample and that there would be a distribution mismatch when deploying it to all the unlabeled hundreds of millions of TESS time series. In contrast, TIDMAD uses exclusively real data from the ABRACADABRA detector, circumventing the simulation-to-reality transfer gap. While the injected axion signals are synthetic, they are produced directly by the detector's calibration hardware rather than via computational simulation, preserving real noise and systematics while enabling controlled signal injection at known frequencies and amplitudes.

\textit{Evolving experiments.} Real experiments evolve: detector noise floors shift between observing runs, pipelines are reprocessed, and hardware changes between design generations. PhyTS captures a single snapshot of each experiment and is intended primarily as a testbed for AI methods on representative scientific data, rather than as a long-term benchmark of what is physically achievable in each domain. Performance numbers should accordingly be read as method comparisons under fixed conditions, not as the current state of the art for any particular physics measurement.

\textit{Evaluation protocols vs. scientific measurement.} The metrics and task formulations in PhyTS are designed to give meaningful, reproducible comparisons between AI methods, and they correctly reflect the relative improvements one would expect from better models on the underlying signal-extraction problems. They are not, however, substitutes for the rigorous statistical procedures used in the corresponding physics analyses. Quantities such as detection significance, parameter-estimation uncertainties, systematic error budgets, look-elsewhere corrections, and calibration against instrument response are deliberately abstracted away. Any downstream scientific claim would require embedding the method within the full domain-specific analysis chain and its associated uncertainty quantification.

\subsection{Conclusion}
We introduce PhyTS, a unified benchmark suite for scientific time series spanning a broad range of sampling rates, sequence lengths, and noise regimes. As a result, PhyTS addresses a key gap that has left the machine learning community without standardized scientific time series data for foundation model development.

Across the benchmark tasks, we find fundamental challenges in applying current ML to scientific time series. While time series foundation models perform competitively on classification tasks, in the zero-shot setting they consistently underperform on weak-signal recovery and precise parameter estimation, becoming competitive on the TESS rotation task only after fine-tuning; these are central to scientific discovery.
Moreover, even when trained in a task-specific manner, conventional architectures have significant limitations. Across all models, we observe three recurring failure modes: (1) poor sensitivity to multi-scale structure, with performance varying significantly across datasets with different frequency content and sampling rates, (i.e. as seen when comparing results from Stars \& exoplanets with neutrino mass); (2) inadequate adaptation to realistic, non-Gaussian noise, leading to degraded performance in detector-like environments (i.e. when comparing poor performance of Gravitational waves and Dark Matter); and (3) a lack of physics-inspired inductive biases, resulting in violations of known physics principles, limiting the utility for scientific inference (i.e. when considering the large Neutrino Mass variation).

Despite overall modest performance, state-space models consistently achieve stronger results across tasks when trained specifically for each domain. This suggests that their inductive bias toward temporal continuity and dynamical evolution is well aligned with the structure of many physical systems, which often exhibit long-range, non-Markovian dependencies. These findings point toward the promise of models that more explicitly incorporate temporal and physics-based structure. More broadly, they motivate the development of unified training paradigms for scientific time series, potentially enabling foundation models that generalize across diverse physical domains while remaining faithful to underlying physical principles.

Cross-domain transfer across the four PhyTS subsets remains the next step the benchmark is designed to enable. By providing standardized datasets, tasks, and baselines grounded in real experimental challenges, PhyTS motivates the development of foundation models specifically optimized for scientific time series. We expect that pretraining on PhyTS will not only accelerate physics discovery but also advance general time series modeling in industry, where non-stationary signals, complex noise, and weak events are likewise prevalent but understudied. PhyTS thus offers a reproducible foundation for developing robust, interpretable, and physically grounded machine learning methods, ultimately equipping models with the data they need to excel at scientific discovery.

\begin{ack}
This research was supported by the MIT Generative AI Impact Consortium (MGAIC) project ``Building a Time Series Foundation Model to Listen to the Universe''.

This paper includes data collected with the TESS mission, obtained from the MAST data archive at the Space Telescope Science Institute (STScI). Funding for US Institutions for the TESS mission is provided by the NASA Explorer Program. STScI is operated by the Association of Universities for Research in Astronomy, Inc., under NASA contract NAS5–26555.

KY was supported in part by the Henry W. Kendall (1955) Fellowship Fund. CR acknowledges the financial support of the National Science Foundation under Cooperative Agreement PHY-2019786 (NSF AI Institute for Artificial Intelligence and Fundamental Interactions, http://iaifi.org/). BA and TKR were supported by the Hector foundation. JTF is supported by the National Science Foundation Graduate Research Fellowship under Grant No. 2141064. MK acknowledges The Kavli Foundation for their
financial support in the framework of the Kavli Scholarship given to MK from
25/9/2023–30/9/2026, including facilitation of MK’s research visit to the MIT Kavli Institute for Astrophysics and Space Research in the fall of 2025. MK receives funding from the Research Foundation Flanders (FWO) under grant G051626N.

This work was supported by the Innovative Health Initiative Joint Undertaking (IHI JU) under Grant Agreement No. 101252995 (HORIZON-JU-IHI-2025-09: “GENz-trials – Revolutionizing Clinical Trials to Optimize Assessment of Healthcare Innovations”), by the European Union’s Horizon Europe research and innovation programme under Grant Agreement No. 101095384 (HORIZON-HLTH-2022-IND-13: “Privacy compliant health data as a service for AI development (PHASE IV AI)”), and received funding from the Flemish Government (AI Research Program).

\end{ack}

\bibliographystyle{unsrtnat}
\bibliography{references}
\newpage
\appendix
\label{Sect:appendix}
\section{Metadata Description}\label{appendix:metadata}
All data are publicly available on Hugging Face \href{https://huggingface.co/datasets/PhyTS-team/PhyTS-bench}{PhyTS-team/PhyTS-bench} with download scripts available on our GitHub \href{https://github.com/kyoon-mit/PhyTS}{https://github.com/kyoon-mit/PhyTS}.
\subsubsection*{LIGO}
The LIGO dataset consists of training, validation, and test samples. Each ``sample'' is defined as a set of two 64\,s strain time series, one per gravitational-wave detector, plus a complete description of the binary neutron star source parameters. For each detector, two time series are provided, one containing only the injected signal and the other only the background. The strain is obtained by the arithmetic sum of the signal and background arrays. Both are whitened using the same whitening filter.

For training, the dataset is provided in signal-to-noise ratio (SNR) bins of 5, from 5 to 50, resulting in 9 bins total ([5, 10], [10, 15], ..., [45, 50]). Each SNR bin contains 80,000 gravitational wave samples. The dataset is generated according to a uniform SNR prior distribution per bin. For validation and testing, the dataset is provided in a single SNR bin from 5 to 50, following from the priors in Table~\ref{tab:ligo-prior} and rejection-sampled according to $5 \le \mathrm{SNR} \le 50$. The resulting SNR distribution roughly follows $(\mathrm{SNR})^{-4}$. A total of 180{,}000 validation and 1{,}000{,}000 test samples are provided. For all training, validation, and test samples, the injected signal waveforms are generated from the parameters that are drawn from the priors in Table~\ref{tab:ligo-prior}.

The dataset is provided in hdf5 format. All files in the train, validation, and test splits contain 100 samples each, about 210 MB per file.

\begin{table}[h]
    \caption{Prior distributions used to sample LIGO waveform parameters. Masses are in $M_\odot$ and angles in radians.}
    \label{tab:ligo-prior}
    \centering
    \small
    \begin{tabular}{l|p{4cm}|l}
        \toprule
        Parameter & Distribution & Range \\
        \midrule
        Primary mass\footnotemark[1]  & Triangular  & $[1.0,\, 2.5]$, mode=2.5 \\
        Secondary mass                & Uniform     & $[1.0,\, \text{primary mass}]$ \\
        Redshift                      & Uniform in comoving volume and source-frame time & $[0,\, 0.15]$ \\
        Primary spin magnitude        & Uniform     & $[0,\, 0.4]$ \\
        Secondary spin magnitude      & Uniform     & $[0,\, 0.4]$ \\
        Primary spin tilt             & Sine\footnotemark[2] & $[0,\, \pi]$ \\
        Secondary spin tilt           & Sine        & $[0,\, \pi]$ \\
        Spin azimuthal separation     & Uniform     & $[0,\, 2\pi]$ \\
        Precession cone azimuth       & Uniform     & $[0,\, 2\pi]$ \\
        Right ascension               & Uniform     & $[0,\, 2\pi]$ \\
        Declination                   & Cosine\footnotemark[3] & $[-\pi/2,\, \pi/2]$ \\
        Inclination\footnotemark[4]   & Sine        & $[0,\, \pi]$ \\
        Polarization angle            & Uniform     & $[0,\, \pi]$ \\
        Coalescence phase             & Uniform     & $[0,\, 2\pi]$ \\
        \bottomrule
    \end{tabular}
\end{table}
\footnotetext[1]{Component masses are sorted such that $m_2 \le m_1$; the prior on $m_2$ is therefore conditional on the sampled value of $m_1$.}
\footnotetext[2]{$p(\theta) \propto \sin\theta$, $0 \le \theta \le \pi$.}
\footnotetext[3]{$p(\delta) \propto \cos\delta$, $-\pi/2 \le \delta \le \pi/2$.}
\footnotetext[4]{Sampled as the angle between the total angular momentum and the line of sight, $\theta_{JN}$. The stored \texttt{inclination} field in Table~\ref{tab:ligo-dataset-fields} is the angle between the orbital angular momentum and the line of sight.}
\addtocounter{footnote}{3}

\begin{table}[h]
    \caption{LIGO Dataset field descriptions}
    \label{tab:ligo-dataset-fields}
    \centering
    \small
    \begin{tabular}{p{2.3cm}|l|p{5.8cm}}
    \toprule
    \textbf{Parameter} & \textbf{Type, Size} & \textbf{Description} \\ 
    \midrule
        \texttt{whitened\_signal} & size=(2, 131072), dtype=float32 & Whitened
  injected waveform \\
        \texttt{whitened\_bkg}    & size=(2, 131072), dtype=float32 & Whitened
  detector background (no injection) \\
        \hline
        \texttt{mass\_1}, \texttt{mass\_2} & dtype=float32 & Component
  masses, $m_1 \ge m_2$ [$M_\odot$] \\
        \texttt{chirp\_mass} & & Chirp mass \newline $\mathcal{M}_c =
  (m_1 m_2)^{3/5} / (m_1 + m_2)^{1/5}$ [$M_\odot$] \\
        \texttt{mass\_ratio} & & Mass ratio $q = m_2 / m_1 \le 1$ \\
        \hline
        \texttt{redshift} & dtype=float32 & Redshift \\
        \hline
        \texttt{a\_1}, \texttt{a\_2}       & dtype=float32 &
  Dimensionless spin magnitudes \\
        \texttt{tilt\_1}, \texttt{tilt\_2} & & Spin tilt
  angles [rad] \\
        \texttt{phi\_12}                   & & Azimuthal angle separating
  component spins [rad] \\
        \texttt{s1x}, \texttt{s1y}, \texttt{s1z}, \newline
        \texttt{s2x}, \texttt{s2y}, \texttt{s2z} & &
  Cartesian spin components \\
        \hline
        \texttt{ra}          & dtype=float32 & Right ascension of the source
  [rad] \\
        \texttt{dec}         & & Declination of the source [rad] \\
        \texttt{inclination} & & Angle between the orbital angular momentum
  and the line of sight [rad] \\
        \texttt{psi}         & & Polarization angle [rad] \\
        \texttt{phi\_c}      & & Coalescence phase [rad] \\
        \hline
        \texttt{snr}       & dtype=float32            & Network signal-to-noise ratio \\
        \texttt{ifo\_snrs} & size=(2,), dtype=float32 & Interferometer signal-to-noise ratios \\
        \bottomrule
    \end{tabular}
\end{table}

\subsubsection*{TESS}
The TESS dataset is broken into training, validation and test data, which are identically constructed. There is a set for the classification and one for regression task. The classification labels are \{\texttt{APERIODIC}, \texttt{CONTACT\_ROT}, \texttt{DSCT\_BCEP}, \texttt{ECLIPSE}, \texttt{GDOR\_SPB}, \texttt{RRLYR\_CEPH}, \texttt{SOLARLIKE}, \texttt{INSTRUMENT}\}.
The near-core rotation rates were derived following the methodology of~\cite{aerts2025}. The~\cite{aerts2025} methodology was calibrated on a restricted stellar-mass range after amplitude filtering, a step not applied in~\cite{kliapets2026}; reference frequencies should therefore be treated as approximate outside the original calibration regime. The data are in parquet format. Exact specifications can be found in Table~\ref{tab:dataset-fields-tess}.

\begin{table}[h]
  \caption{TESS Dataset field descriptions}
  \label{tab:dataset-fields-tess}
  \centering
  \small
  \begin{tabular}{l|l|p{9cm}}
    \toprule
    \textbf{Parameter} & \textbf{Type, Size} & \textbf{Description} \\
    \midrule
    \texttt{GaiaID} & dtype=int & Unique Gaia DR3 Identifier \\
    \texttt{TIC} & dtype=int & TESS Input Catalog Identifier \\
    \texttt{sector} & dtype=int & TESS Observing Sector (\url{https://tess.mit.edu/observations/}) \\
    \hline
    \texttt{label} & dtype=string & Class label [for the classification task] \\
    \texttt{frot} & dtype=double & Near-core rotation rate of the star [for the regression task] \\
    \texttt{frot\_err} & dtype=double & Near-core rotation rate error [for the regression task] \\
    \hline
    \texttt{time} & dtype=list, float & Time stamps in BTJD (Barycentric TESS Julian Date. Corrected for light travel time to solar system barycenter) \\
    \texttt{flux} & dtype=list, float & Time series measurements in normalized flux \\
    \bottomrule
  \end{tabular}
\end{table}

\subsubsection*{TIDMAD}
The TIDMAD dataset is broken into training and validation data which are identically constructed differing only by the time at which the detector data was taken. This temporal difference results in variable detector noise conditions. There are 20 hdf5 files ($\simeq$ 4 GB/file) in both training and validation datasets. Each file contains 200 examples and the associated meta data. Each example is a set of ch1 time series, ch2 time series, and injected frequency. Specifications are listed in Table~\ref{tab:dataset-fields-tidmad}.
\begin{table}[h]
  \caption{TIDMAD Dataset field descriptions}
  \label{tab:dataset-fields-tidmad}
  \centering
  \small
  \begin{tabular}{l|l|p{7cm}}
    \toprule
    \textbf{Parameter} & \textbf{Type, Size} & \textbf{Description} \\
    \midrule
    \texttt{chunk\_length} & dtype=int & Number of samples per example \\
    \texttt{n\_chunks} & dtype=int & Number of examples per file \\
    \texttt{sample\_rate\_hz} & dtype=int & Data taking sample rate in Hz \\
    \texttt{signal\_freq\_choices} & size=(618,), dtype=float64 & Array of signal frequencies injected across the full dataset, all files \\
    \hline
    \texttt{signal\_frequency} & size=(200,1), dtype=float32 & Injected frequency for the example in Hz (\texttt{signal\_frequency[i]} is the injected signal frequency for example \texttt{i}) \\
    \texttt{time\_series\_ch1} & size=(200,10M), dtype=float32 & Noisy time series for the example in DAQ units (\texttt{time\_series\_ch1[i]} is the ch1 time series for example \texttt{i}) \\
    \texttt{time\_series\_ch2} & size=(200,10M), dtype=float32 & Signal time series for the example in DAQ units (\texttt{time\_series\_ch2[i]} is the ch2 time series for example \texttt{i}) \\
    \bottomrule
  \end{tabular}
\end{table}

In axion dark matter experiments, reducing detector noise directly increases detector sensitivity to weaker dark matter signals. Maintaining a high SNR across the full injected frequency range probes the full range of dark matter masses. As a result, models are scored on their averaged SNR across the full validation dataset. The baseline denoising score of 1.0 is based on analysis of the raw, undenoised SQUID time series data; higher scores indicate better performance, with a max score of 10.0. See \cite{fry2025tidmad} for denoising score details.

\subsubsection*{Project 8}
The Project 8 dataset is broken into training, validation, and test datasets which are identically constructed.
All contain a set of electron events with randomized energy, pitch angle, and radius parameters. The data are divided into hdf5 files with $\sim5000$ electrons per file; each file is about 5 GB, with the exception of one, which has fewer electrons and is smaller.
There are about 50,000 electrons total in the dataset. The total dataset size is about 50 GB.
The train dataset contains 8 hdf5 files, the validation dataset has 1 hdf5 file, and the test dataset has 2 (including the smaller file). The experiments presented in the publication use \texttt{output\_ts\_I + output\_ts\_I\_cav\_noise} and \texttt{output\_ts\_Q + output\_ts\_Q\_cav\_noise} as inputs (noisy in-phase and quadrature time series). The target for regression is \texttt{energy\_eV} (truth value for energy of the electron, in eV). Other truth values for physics parameters are provided as well, as described in Table \ref{tab:project8-dataset-fields}.

Models are evaluated on their ability to minimize the RMSE of the difference between the true and predicted energy, as well as to maximize the $R^2$ value.  We provide a mean baseline for comparison, with an RMSE of 28.83 eV and an $\text{R}^2$ of 0.000.  The S4D model performs best, with an RMSE of 15.68 and an $\text{R}^2$ of 0.704.  The CNN and LinOSS models perform similarly, with RMSE values of about 20.  The zero-shot foundation models generally perform poorly, with RMSE values of 25.22-26.61 and $\text{R}^2$ values of 0.149-0.236.  Of these, the MOMENT- and Chronos-based methods perform best, but none perform as well as the trained models.  

\begin{table}[h]
  \caption{Project 8 Dataset field descriptions}
  \label{tab:project8-dataset-fields}
  \centering
  \small
  \begin{tabular}{l|l|p{5.5cm}}
    \toprule
    \textbf{Parameter} & \textbf{Type, Size} & \textbf{Description} \\
    \midrule
    \texttt{output\_ts\_I} & size=(24576,), dtype=float32 & In-phase signal time series \\
    \texttt{output\_ts\_Q} & size=(24576,), dtype=float32 & Quadrature signal time series \\
    \texttt{output\_ts\_I\_cav\_noise} & size=(24576,), dtype=float64 & In-phase cavity (frequency-dependent) noise time series \\
    \texttt{output\_ts\_Q\_cav\_noise} & size=(24576,), dtype=float64 & Quadrature cavity (frequency-dependent) noise time series \\
    \texttt{output\_ts\_I\_gauss\_noise} & size=(24576,), dtype=float64 & In-phase Gaussian noise time series \\
    \texttt{output\_ts\_Q\_gauss\_noise} & size=(24576,), dtype=float64 & Quadrature Gaussian noise time series \\
    \hline
    \texttt{energy\_eV} & dtype=float32 & Truth value for energy of the electron (target for regression), in eV \\
    \texttt{avg\_carrier\_frequency\_Hz} & dtype=float32 & Truth value for average cyclotron frequency of the electron, in Hz \\
    \texttt{start\_carrier\_frequency\_Hz} & dtype=float32 & Truth value for starting cyclotron frequency of the electron, in Hz \\
    \texttt{avg\_axial\_frequency\_Hz} & dtype=float32 & Truth value for average axial frequency of the electron, in Hz \\
    \texttt{pitch\_angle\_deg} & dtype=float32 & Truth value for pitch angle (direction of the electron's momentum with respect to the magnetic field), in degrees \\
    \texttt{radius\_input\_m} & dtype=float32 & Truth value for starting radius of the electron before one trajectory step, in meters \\
    \texttt{radius\_m} & dtype=float32 & Truth value for starting radius of the electron after one trajectory step, in meters \\
    \texttt{radius\_phase} & dtype=float32 & Truth value for instantaneous polar angle in the X--Y plane of the electron's starting position \\
    \texttt{slope\_Hz} & dtype=float32 & Truth value for slope of the track in spectrogram space, in Hz/s \\
    \bottomrule
  \end{tabular}
\end{table}

\section{Note on Statistical Reporting}\label{appendix:stat}
Baseline results in Table \ref{tab:results} are reported as single-seed point estimates to reflect practical computational constraints and because the benchmark's primary contribution is the dataset suite and task formulations rather than definitive architectural rankings. For applications where method comparison is the focus, we recommend that users run multiple seeds (3–5) and report mean$\pm$ std. We provide example hyperparameter ranges 
in the open-source code repository to facilitate such comparisons. Foundation-model results are likewise single-seed and evaluated on a single fixed split. To quantify test-set sampling variance on TESS regression, we resample the 63 test stars with replacement (5,000 bootstrap draws, all light curves of a drawn star kept together). The best model, Time-MoE Full SFT, obtains $R^2=0.746$ with a 95\% interval of $[0.50, 0.85]$; intervals for the other fine-tuned models are of similar width, and the paired difference between Time-MoE Full SFT and the next two models (MOIRAI Full SFT, MOMENT LoRA) is not significant (95\% intervals $[-0.05, 0.12]$ and $[-0.03, 0.12]$).

\section{Number of Model Parameters}\label{appendix:param}
For the LinOSS, S4D, and CNN models trained on our data, the number of model parameters are presented below in Table \ref{tab:num_parameters} corresponding to the model results in Table \ref{tab:results}.
\begin{table}[h]
  \caption{Number of parameters for the model results in Table \ref{tab:results}.}
  \label{tab:num_parameters}
  \centering
  \small
  \setlength{\tabcolsep}{4pt}
  \begin{tabular}{@{}l|c|c|c|c@{}}
    \toprule \textbf{Model}
    & \textbf{Gravitational Waves}
    & \textbf{Stars \& Exoplanets} 
    & \textbf{Dark Matter} 
    & \textbf{Neutrino Mass} \\
    \midrule

    LinOSS \citep{rusch2025linoss}  & 400K & 300K & 200K & 400K \\
    S4D    \citep{S4D}              & 270K & 300K & -- & 300K \\
    CNN                             & 390K & 300K & 191K & 906K \\
    \bottomrule
  \end{tabular}
\end{table}

The number of parameters in the foundation models from Table \ref{tab:results} are presented in Table~\ref{tab:fm-overview}. For all zero-shot foundation model benchmarks across the datasets, the parameter number was constant.

In Table~\ref{tab:tess_benchmarks_non_fms}, we additionally assess the impact of changing the number of model parameters for TESS.

\begin{table}[h]
\centering
\caption{Foundation-model checkpoints benchmarked at the \texttt{base} size. Params is the exact \texttt{sum(p.numel())} of the publicly distributed checkpoint; for Time-MoE this is the total parameter count, of which $\sim 50$\,M are active per token under its Mixture-of-Experts routing. $d$ is the per-channel embedding dimension; Pool is the intra-window pooling, chosen to match each architecture's pretraining objective.}
\label{tab:fm-overview}
\setlength{\tabcolsep}{6pt}\small
\begin{tabular}{l l l r r l}
\toprule
Model        & Architecture        & Pretraining       & Params   & $d$  & Pool \\
\midrule
MOMENT~\citep{goswami2024moment}     & encoder (T5)          & masked recon.    & 109.6\,M  & 768  & mean \\
MOIRAI~\citep{woo2024moirai}         & encoder, any-variate  & masked recon.    &  91.4\,M  & 768  & mean \\
Chronos~\citep{ansari2024chronos}    & encoder--decoder (T5) & forecasting      & 201.4\,M  & 768  & mean \\
TimesFM~\citep{DasTimesFM}       & causal decoder        & forecasting      & 203.6\,M  & 1280 & last \\
Time-MoE~\citep{shi2025timemoe}      & causal MoE decoder    & forecasting      & 113.4\,M  & 384  & last \\
Granite-TTM~\citep{ekambaram2024tiny} & channel mixer         & masked recon.    &   0.52\,M & 192  & mean \\
\bottomrule
\end{tabular}
\end{table}

\begin{table}[h]
\centering
\caption{Custom model benchmarks on the PhyTS-bench TESS subset on both \textit{classification} and \textit{regression} tasks. Shown are the mean balanced-accuracies of the top-3 models for each model type and size, determined via a hyperparameter sweep of 100 iterations.}
\label{tab:tess_benchmarks_non_fms}

\textbf{Classification} (\texttt{test/balanced\_acc}, top-3 mean)

\vspace{4pt}
\begin{tabular}{lcccc}
  \toprule
  \textbf{Model} & \textbf{{\raise0pt\hbox{$\sim$}}10k} & \textbf{{\raise0pt\hbox{$\sim$}}100k} & \textbf{{\raise0pt\hbox{$\sim$}}300k} & \textbf{{\raise0pt\hbox{$\sim$}}700k} \\
  \midrule
  LinOSS         & 0.812 & 0.855 & 0.843 & 0.855 \\
  S4D            & 0.791 & 0.858 & 0.887 & 0.878 \\
  CNN            & 0.847 & 0.859 & 0.851 & 0.856 \\
  \bottomrule
\end{tabular}

\vspace{10pt}

\textbf{Regression} (\texttt{test/r2}, top-3 mean)

\vspace{4pt}
\begin{tabular}{lcccc}
  \toprule
  \textbf{Model} & \textbf{{\raise0pt\hbox{$\sim$}}10k} & \textbf{{\raise0pt\hbox{$\sim$}}100k} & \textbf{{\raise0pt\hbox{$\sim$}}300k} & \textbf{{\raise0pt\hbox{$\sim$}}700k} \\
  \midrule
  LinOSS         & 0.536 & 0.589 & 0.612 & 0.598 \\
  S4D            & 0.581 & 0.624 & 0.665 & 0.522 \\
  CNN            & 0.573 & 0.580 & 0.617 & 0.591 \\
  \bottomrule
\end{tabular}

\end{table}

\newpage

\section{Foundation-model probing on TESS and Project~8}
\label{appendix:fm}

This appendix specifies the six time-series foundation models (TSFMs) we benchmark (\ref{appendix:fm:models}), the preprocessing each dataset undergoes before reaching the backbone (\ref{appendix:fm:data}), the three fine-tuning regimes evaluated (\ref{appendix:fm:protocol}), and the per-model results (\ref{appendix:fm:results}). We report zero-shot probing on TESS and Project~8, and additionally LoRA and full supervised fine-tuning (SFT) on TESS. Fine-tuning is not reported for LIGO, TIDMAD, or Project~8; the substantially longer sequence lengths of these subsets make 
fine-tuning six foundation models particularly computationally expensive.

\subsection{Foundation-model checkpoints}
\label{appendix:fm:models}

We evaluate six publicly-released TSFMs at the \texttt{base} size (Table~\ref{tab:fm-overview}), chosen to span the architectural families currently represented in the open ecosystem. Each backbone was pre-trained on heterogeneous multi-domain corpora (energy, retail, weather, traffic, finance, biomedical, and synthetic) under one of two objectives. \emph{Masked-patch reconstruction}: MOMENT \citep{goswami2024moment}, MOIRAI \citep{woo2024moirai}, Granite-TTM \citep{ekambaram2024tiny}. \emph{Autoregressive next-step forecasting}: Chronos \citep{ansari2024chronos}, TimesFM \citep{DasTimesFM}, Time-MoE \citep{shi2025timemoe}. Each backbone $f_\theta : \mathbb{R}^{L} \to \mathbb{R}^{L\times d}$ maps a fixed-length univariate window of $L$ samples to a sequence of $d$-dimensional hidden states, which downstream tasks consume via an intra-window pooling operation $\mathrm{pool} : \mathbb{R}^{L\times d}\to\mathbb{R}^{d}$ (Table~\ref{tab:fm-overview}, last column) and a small task head. Together the six checkpoints span from $\sim$0.5\,M to $\sim$200\,M parameters and three qualitatively distinct inductive biases: bidirectional attention, causal attention, and channel mixing.

\subsection{Datasets and preprocessing}
\label{appendix:fm:data}

\paragraph{TESS.}
The TESS subset comprises $25{,}935$ light curves labelled with one of eight stellar-variability classes (\textsc{aperiodic}, \textsc{contact\_rot}, \textsc{dsct\_bcep}, \textsc{eclipse}, \textsc{gdor\_spb}, \textsc{instrument/junk}, \textsc{rrlyr\_ceph}, \textsc{solarlike}); the $4{,}183$ curves with measured rotation frequency $f_{\mathrm{rot}}$ (cycles/day) define a regression task. Curves vary in length (median $\approx 1068$ samples). We pad with the last observed flux value or right-truncate to $L=1024$ samples, split the tensor into two contiguous $512$-sample windows, embed each with the backbone, and mean-pool the two embeddings. The $10$-min and $30$-min TESS cadence sectors are mixed without separation, treating each tensor as cadence-agnostic. Foundation models use the official 80/10/10 split grouped by Gaia DR3 ID (Section~3), the same split as the supervised baselines: 20,746\,/\,2,600\,/\,2,589 light curves for classification and 3,316\,/\,441\,/\,400 for regression, after removing 26 entries with non-positive $f_{\mathrm{rot}}$. No star appears in more than one partition.

\paragraph{Project~8.}
Project~8 provides simulated CRES (cyclotron radiation emission spectroscopy) data with a simulated cavity noise model. Each signal is comprised of two physically-motivated noisy channels (in-phase and quadrature components of the signal) of length $24{,}576$ samples paired with a starting electron energy in eV (training mean $\mu_y=18549.91$~eV, $\sigma_y=28.83$~eV). Since $24{,}576$ exceeds every backbone's native context, we tile each trace into $n=49$ overlapping windows of length $L_{\mathrm{win}}=512$ with start offsets evenly spaced as $\mathrm{linspace}(0,\,L-L_{\mathrm{win}},\,n)$, so the last window aligns with the trace end (adjacent overlap $\sim 11$ samples, $\sim 2\%$). The two I/Q channels are processed independently (channel-univariate inference): per-window embeddings are produced with the wrapper's native pooling (Table~\ref{tab:fm-overview}), then mean-pooled across the $49$ windows, and the two per-channel results are concatenated into one $(2 d)$-dimensional feature vector per trace. We use the canonical pre-materialised split: $40{,}000$ train, $5{,}000$ val, $5{,}600$ test traces.

\subsection{Probing and fine-tuning protocol}
\label{appendix:fm:protocol}

We evaluate three regimes. All runs share the same seed and the same star-disjoint split as the supervised baselines, so cross-model differences reflect model and adaptation strategy, not data variation.

\paragraph{Zero-shot (TESS, Project~8, LIGO)}
The backbone is frozen and a closed-form linear head is fit to its embeddings: multinomial logistic regression ($C=1.0$) for TESS classification, Ridge regression ($\alpha=1.0$) for TESS regression, Project~8, and
LIGO regression. Features and regression targets are z-scored using the statistics of the split the head is fit on, with inverse z-scoring applied before computing physical-unit metrics. For TESS and Project~8 the
head is fit on the training split. For LIGO, whose training split SNR distribution is not the same as those of the validation and test splits (see Appendix~\ref{appendix:metadata}), the
head is fit on the validation split and evaluated on the held-out test split.

\paragraph{LoRA and Full SFT (TESS only).}
The trainable head is a 3-layer MLP ($d \to 256 \to 128 \to \textrm{output}$) with LayerNorm and GELU between layers and dropout $p=0.1$. Both regimes optimise with AdamW (weight decay $10^{-4}$, default $\beta$), select the best-validation checkpoint (cross-entropy for classification, MSE for regression), and apply early stopping with the patience listed in Table~\ref{tab:fm-hparams}. \emph{LoRA} attaches rank-$r$ adapters to all attention $q/k/v/o$ projections of the backbone and trains them jointly with the head; Granite-TTM contains no attention projections and is wrapper-skipped under LoRA. \emph{Full SFT} unfreezes every backbone parameter and trains it alongside the head at a smaller learning rate. Project~8 is restricted to the zero-shot regime because its $24{,}576$-sample input length combined with backbone-gradient memory pressure exceeds the walltime and memory envelope of the GPUs available to us.

\begin{table}[h]
\centering
\caption{Fine-tuning hyperparameters (TESS only). Patience is measured in epochs of no validation improvement. All backbones and both tasks use the listed values.}
\label{tab:fm-hparams}
\setlength{\tabcolsep}{6pt}\small
\resizebox{\linewidth}{!}{
\begin{tabular}{l c c c c c c c c}
\toprule
Regime    & Optimiser & Backbone LR & Head LR & WD & Batch & Epochs & Patience & Adapter \\
\midrule
LoRA      & AdamW & $10^{-4}$ & $10^{-3}$ & $10^{-4}$ & 16 & 100 & 20 & $r{=}8$, $\alpha{=}16$ on $q/k/v/o$ \\
Full SFT  & AdamW & $10^{-5}$ & $10^{-3}$ & $10^{-4}$ &  4 &  30 &  5 & all backbone parameters \\
\bottomrule
\end{tabular}
}
\end{table}

\subsection{Results}
\label{appendix:fm:results}

\paragraph{Metrics.}
Classification reports balanced accuracy $\mathrm{Bal.\,Acc}=\frac{1}{C}\sum_{c=1}^{C}\mathrm{recall}_{c}$ ($C=8$), the unweighted mean of per-class recall, which is robust to the dataset's class imbalance. Regression reports $R^{2}=1-\mathrm{SSR}/\mathrm{SST}$, with $\mathrm{SSR}=\sum_i (y_i-\hat{y}_i)^{2}$ and $\mathrm{SST}=\sum_i (y_i-\bar{y})^{2}$ computed on the test split (the predict-mean baseline therefore attains $R^{2}=0$). Project~8 additionally reports $\mathrm{RMSE}=\sqrt{\mathrm{SSR}/N}$ in physical eV.

\paragraph{TESS.}
Table~\ref{tab:tess-fm} reports test-set balanced accuracy (classification) and $R^2$ (regression) across all three regimes. Fine-tuning improves over zero-shot probing for every backbone on both tasks. Time-MoE Full SFT achieves the strongest balanced accuracy (0.8774), and LoRA recovers most of that gain at $\sim10^{-3}$ of the trainable parameters (TimesFM 0.8686, Time-MoE 0.8671). TimesFM is the exception: its Full-SFT balanced accuracy (0.8386) falls three points below its LoRA result. On regression, Time-MoE Full SFT attains the highest $R^2$ (0.7464), followed by MOIRAI Full SFT (0.7175) and MOMENT LoRA (0.7084); fine-tuning raises $R^2$ over the zero-shot probe by 0.21--0.47 for every backbone (fourfold for TimesFM). Granite-TTM shows the largest probe-to-fine-tune gap in classification: its 0.7028 zero-shot balanced accuracy rises to 0.8001 with Full SFT, at two orders of magnitude fewer parameters than the attention-based backbones. Causal decoders (TimesFM, Time-MoE) are the weakest zero-shot regressors ($R^2=0.151$ and $0.273$), consistent with a last-token representation optimised during pre-training to predict the next step rather than to summarise global properties. On the 63-star regression test set, the paired star-level bootstrap does not separate the top three regressors (Appendix~\ref{appendix:stat}).

\begin{table}[h]
\centering
\caption{TESS test-set results on the official star-disjoint 80/10/10 split. Classification (8-way, $N=2{,}589$ light curves from 609 stars) reports
balanced accuracy (unweighted mean of per-class recall, robust to the
dataset's class imbalance); regression ($f_{\mathrm{rot}}$,
cycles/day; $N=400$ light curves from 63 stars) reports $R^{2}$. Higher is better in every column. The
Granite-TTM LoRA cells are blank because the model has no attention
projections to adapt. Best
per column in \textbf{bold}.}
\label{tab:tess-fm}
\setlength{\tabcolsep}{6pt}\small
\begin{tabular}{l ccc @{\hskip 1.5em} ccc}
\toprule
& \multicolumn{3}{c}{Classification: Bal.\,Acc $\uparrow$} & \multicolumn{3}{c}{Regression: $R^{2}$ $\uparrow$} \\
\cmidrule(lr){2-4} \cmidrule(lr){5-7}
Model        & Zero-shot & LoRA & Full SFT & Zero-shot & LoRA & Full SFT \\
\midrule
MOMENT       & 0.8322 & 0.8473 & 0.8475          & \textbf{0.4318} & \textbf{0.7084} & 0.6705 \\
MOIRAI       & 0.8304          & 0.8635 & 0.8688          & 0.4230 & 0.6707 & 0.7175 \\
Chronos      & \textbf{0.8451}          & 0.8572 & 0.8516          & 0.3962 & 0.6019 & 0.5716 \\
TimesFM      & 0.8277          & \textbf{0.8686} & 0.8386          & 0.1509 & 0.6128 & 0.6135 \\
Time-MoE     & 0.7913          & 0.8671 & \textbf{0.8774} & 0.2727 & 0.6662 & \textbf{0.7464} \\
Granite-TTM  & 0.7028          &      N/A       & 0.8001          & 0.3660 &             & 0.5815 \\
\bottomrule
\end{tabular}
\end{table}

\begin{figure}[h]
\centering
\includegraphics[width=\linewidth]{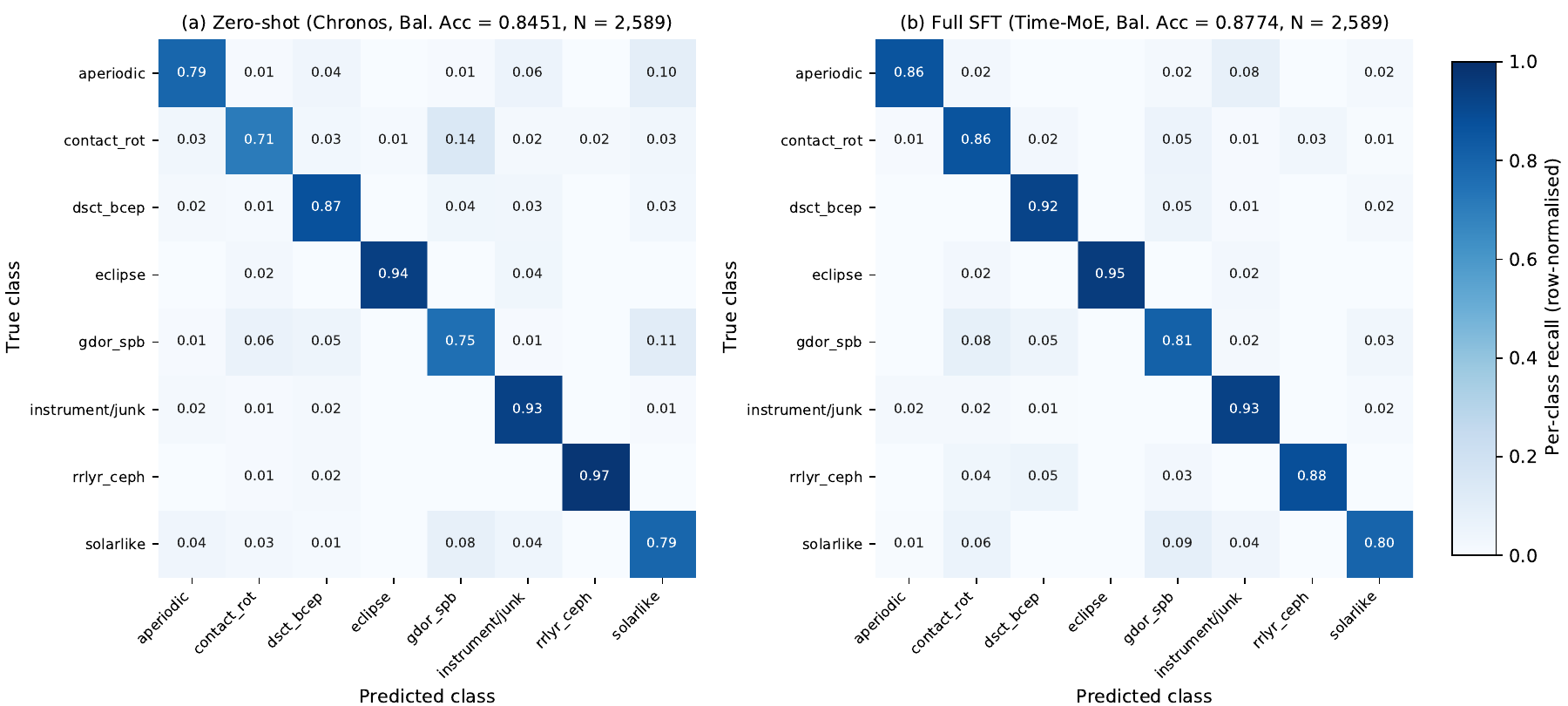}
\caption{Row-normalised confusion matrices on the TESS classification test
split ($N=2{,}589$) for the strongest model in each adaptation regime. Each
cell is per-class recall: row $i$ sums to one, and the diagonal is recall on the
true class. (a) The best zero-shot probe (Chronos) is weakest on
\textsc{contact\_rot} (recall 0.71, with 14\% of curves assigned to
\textsc{gdor\_spb}) and \textsc{gdor\_spb} (0.75, leaking 11\% to
\textsc{solarlike}), reflecting overlap in low-frequency variability that a
frozen embedding does not separate. (b) Full fine-tuning of Time-MoE lifts
recall most for \textsc{contact\_rot} (0.71 $\to$ 0.86), \textsc{aperiodic}
(0.79 $\to$ 0.86) and \textsc{gdor\_spb} (0.75 $\to$ 0.81), and removes most of
the leakage into \textsc{solarlike} (from \textsc{aperiodic}: 10\% $\to$ 2\%; from
\textsc{gdor\_spb}: 11\% $\to$ 3\%).
\textsc{rrlyr\_ceph} is the one class that loses recall (0.97 $\to$ 0.88).
The largest remaining off-diagonal entry is \textsc{solarlike} $\to$
\textsc{gdor\_spb} (9\%).}
\label{fig:tess_cm}
\end{figure}

\paragraph{Project~8.}
Table~\ref{tab:p8-fm} reports zero-shot test-set results in physical eV. The reference predict-mean baseline has $\mathrm{RMSE}=\sigma_y=28.83$~eV and $R^{2}=0$. MOMENT and Chronos tie at the best zero-shot $\mathrm{RMSE}=25.22$~eV, a $12.5\%$ reduction over predict-mean, with MOMENT marginally better on $R^{2}$ ($0.236$ vs.\ $0.235$). The remaining ordering follows the encoder-style and encoder--decoder backbones, leaving the causal-decoder Time-MoE last at $R^{2}=0.098$. This mirrors the TESS regression ranking and reinforces the same observation: last-token features pre-trained for next-step prediction encode less of the global-property information needed for energy regression than encoder mean-pooled representations of equivalent capacity.

\begin{table}[h]
\centering
\caption{Project~8 starting-energy regression test-set results (zero-shot probing). RMSE is in physical eV (lower is better);
$R^{2}$ is the coefficient of determination (higher is better).
Reference: predict-mean baseline at
$\mathrm{RMSE}=\sigma_y=28.83$~eV, $R^{2}=0$. Best per column in \textbf{bold}.}
\label{tab:p8-fm}
\setlength{\tabcolsep}{8pt}\small
\begin{tabular}{l cc}
\toprule
Model        & RMSE [eV] $\downarrow$ & $R^{2}$ $\uparrow$ \\
\midrule
MOMENT       & \textbf{25.22} & \textbf{0.236} \\
Chronos      & 25.22          & 0.235 \\
TimesFM      & 25.77          & 0.202 \\
MOIRAI       & 26.48          & 0.157 \\
Granite-TTM  & 26.61          & 0.149 \\
Time-MoE     & 27.40          & 0.098 \\
\bottomrule
\end{tabular}
\end{table}

\begin{figure}[h]
\centering
\includegraphics[width=0.62\linewidth]{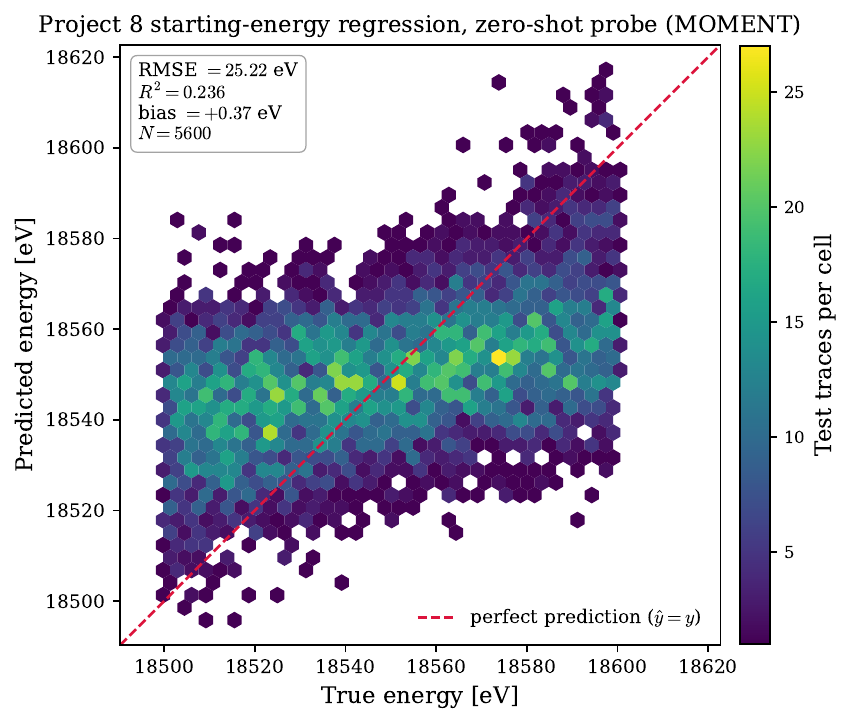}
\caption{Parity plot for the best Project~8 zero-shot probe (MOMENT
embeddings + Ridge head, $\mathrm{RMSE}=25.22$~eV, $R^{2}=0.236$).
Hexbin density of predicted versus true starting energy on the
$N=5{,}600$ test traces; the dashed red line is the perfect-prediction
diagonal $\hat{y}=y$. The mean residual is $+0.37$~eV
(${\sim}1\%$ of $\sigma_y=28.83$~eV), so the predictor is essentially
unbiased and the spread, not the bias, is the limiting factor. The
horizontal banding reflects clustering of the frozen embeddings into a
few preferred prediction levels under the closed-form Ridge map; LoRA
or Full-SFT, which we do not run on Project~8 because of the
$24{,}576$-sample input length, would relax this discretisation.}
\label{fig:p8_parity}
\end{figure}

\section{Uncertainty Quantification and Calibration}
\label{app:uq}

All non-foundation models in Table \ref{tab:results} for the Project~8 subset are trained with a Gaussian negative log-likelihood (NLL) objective, which regresses a per-sample predictive variance $\hat{\sigma}^2$ alongside the mean. We adopt this strategy from domain experts and it is necessary because a significant amount of Project 8 time series may include a non-reconstructable signal. Our trained checkpoints therefore provide predictive uncertainties without any modification or retraining.

\paragraph{Calibration protocol.} On the held-out test set we compute the probability integral transform  of the standardised residuals,
\begin{equation}
    u_i = \Phi\!\left(\frac{y_i - \hat{\mu}_i}{\hat{\sigma}_i}\right),
\end{equation}
where $\Phi$ is the standard normal cumulative distribution function. Under a perfectly calibrated Gaussian predictive distribution the scores $u_i$ are normally distributed, so the empirical CDF of $\{u_i\}$ should lie on the diagonal of a P--P plot. We summarise calibration quantitatively as central-interval coverage: the fraction of test residuals falling within each nominal credible interval derived from $\hat{\sigma}_i$, read at five quantiles of the P--P plot.

\paragraph{Results.} Table~\ref{tab:calibration} reports empirical coverage alongside the signed deviation from the nominal level for both S4D and LinOSS.

\begin{table}[h]
\centering
\caption{Central-interval coverage on the Project~8 held-out test set. Deviation is empirical minus nominal; a perfectly calibrated model has deviation $0$ at every level.}
\label{tab:calibration}
\begin{tabular}{lccccc}
\toprule
\textbf{Nominal coverage} & \textbf{50\%} & \textbf{68\%} & \textbf{90\%} & \textbf{95\%} & \textbf{99\%} \\
\midrule
Empirical (S4D)    & 48.5\% & 68.2\% & 90.5\% & 94.6\% & 97.9\% \\
Deviation (S4D)    & $-1.5\%$ & $+0.2\%$ & $+0.5\%$ & $-0.4\%$ & $-1.1\%$ \\
\midrule
Empirical (LinOSS) & 43.7\% & 61.9\% & 88.2\% & 94.4\% & 98.9\% \\
Deviation (LinOSS) & $-6.3\%$ & $-6.1\%$ & $-1.8\%$ & $-0.6\%$ & $-0.1\%$ \\
\bottomrule
\end{tabular}
\end{table}

S4D tracks the diagonal closely across the full range, with a maximum absolute deviation of $1.5\%$, indicating near-ideal calibration. LinOSS is well calibrated in the tails of the distribution but under-covers appreciably in the core: the empirical 50\% interval contains only $43.7\%$ of residuals ($-6.3\%$ deviation), and a similar shortfall persists at the 68\% level ($-6.1\%$). This discrepancy is itself an informative architectural difference between the two models, and one that aggregate error metrics such as MSE or MAE do not expose.

\paragraph{Scope and planned extensions.} The calibration study above is currently limited to Project~8. The remaining datasets use models trained without a variance-regressing objective; producing calibrated uncertainties for those tasks requires modifying the training procedure and retraining from scratch. We further advocate to consider the P--P diagnostic in benchmarking uncertainty-aware models on physics time-series tasks.

\end{document}